\documentclass[letterpaper]{article}
\usepackage{aaai2027}
\usepackage[hyphens]{url}
\usepackage{graphicx}
\usepackage{natbib}
\usepackage{caption}
\usepackage{booktabs}
\usepackage{amssymb}
\usepackage{amsmath}
\usepackage{tabularx}
\newcolumntype{Y}{>{\centering\arraybackslash}X}
\newcolumntype{C}[1]{>{\hsize=#1\hsize\centering\arraybackslash}X}
\newcommand{\thickhline}{\noalign{\hrule height 0.8pt}}
\newcommand{\fs}[1]{\textbf{#1}}
\newcommand{\nd}[1]{\underline{#1}}

\title{PanoTVP: Panorama-Aware Text-Visual Prompt Collaboration for Open Panoramic Segmentation}
\author{
    Yitao Zhu\textsuperscript{\rm 1},
    Hang Xu\textsuperscript{\rm 1,\rm 3}\corresponding,
    Xinyuan Liu\textsuperscript{\rm 2},
    Tingyu Wang\textsuperscript{\rm 1},\\
    Feng Dai\textsuperscript{\rm 2},
    Chenggang Yan\textsuperscript{\rm 1},
    Shaowei Jiang\textsuperscript{\rm 1}
}
\affiliations{
    \textsuperscript{\rm 1}Hangzhou Dianzi University, Hangzhou, China\\
    \textsuperscript{\rm 2}Institute of Computing Technology, Chinese Academy of Sciences, Beijing, China\\
    \textsuperscript{\rm 3}Zhejiang Key Laboratory of Low Altitude Ubiquitous Networking Technology\\
    \{ytzhu, hxu, tingyu.wang, cgyan, jiangsw\}@hdu.edu.cn, \{liuxinyuan21s, fdai\}@ict.ac.cn
}

\begin{document}

\maketitle

\begin{abstract}
Open panoramic segmentation (OPS) trains models on labeled pinhole images and evaluates them on panoramic scenes under an open target vocabulary. Existing methods mainly adapt visual features to latitude-dependent equirectangular projection (ERP) distortion, while their mask classifiers continue to rely primarily on category-name text prompts, leaving localized source-region appearance cues underexploited. Directly transferring pinhole-derived visual prompts is ineffective because they do not capture ERP distortion and may introduce source-category bias when source and target vocabularies differ. We propose \textbf{PanoTVP}, a source-only framework for panorama-aware text--visual prompt collaboration. Its core \textbf{Text-Visual Prompt Collaboration (TVPC)} module uses frozen target-class text embeddings to retrieve source-region visual evidence and incorporates it into mask-classification logits through a compatibility-gated bounded residual, preserving text-based open-vocabulary recognition. \textbf{Multi-Latitude Panoramic Distortion Synthesis (ML-PDS)} generates matched panorama-like views for segmentation training and prompt-bank construction, while \textbf{Distortion-Consistent Prompt Adaptation (DCPA)} enforces structural, prompt-level, and semantic consistency across original and distorted views. To our knowledge, PanoTVP is the first framework to incorporate text--visual prompt collaboration into OPS. Experiments on Stanford2D3D, DensePASS, and Matterport3D demonstrate an average mIoU improvement of 2.40 points over OOOPS and an average Open mIoU of 48.65.
\end{abstract}

\begin{links}
    \link{Code}{https://github.com/xtt5241/PanoTVP}
\end{links}

\section{Introduction}

Panoramic imagery provides a $360^\circ$ field of view and supports autonomous driving, indoor navigation, embodied perception, and immersive scene understanding. Because deployment categories may not be fully specified in advance, open-vocabulary segmentation aligns dense predictions with pretrained vision--language semantics to recognize classes beyond fixed training labels \cite{radford2021learning,ghiasi2022open,xu2023side}.

Extending this paradigm to panoramic imagery is nontrivial. Equirectangular projection (ERP) introduces latitude-dependent distortion, while panoramic annotations remain scarce. In source-only open panoramic segmentation (OPS), models are trained on labeled pinhole images and evaluated on panoramas whose vocabularies may differ from the source vocabulary \cite{zheng2024open}, requiring geometric transfer to ERP imagery and semantic transfer to potentially unseen target classes. These requirements are coupled: distortion changes visual evidence, while vocabulary mismatch determines whether that evidence matches the queried class. Feature-geometry adaptation alone therefore cannot fully address class-level recognition under vocabulary shift.

\begin{figure}[t]
\centering
\includegraphics[width=0.98\columnwidth]{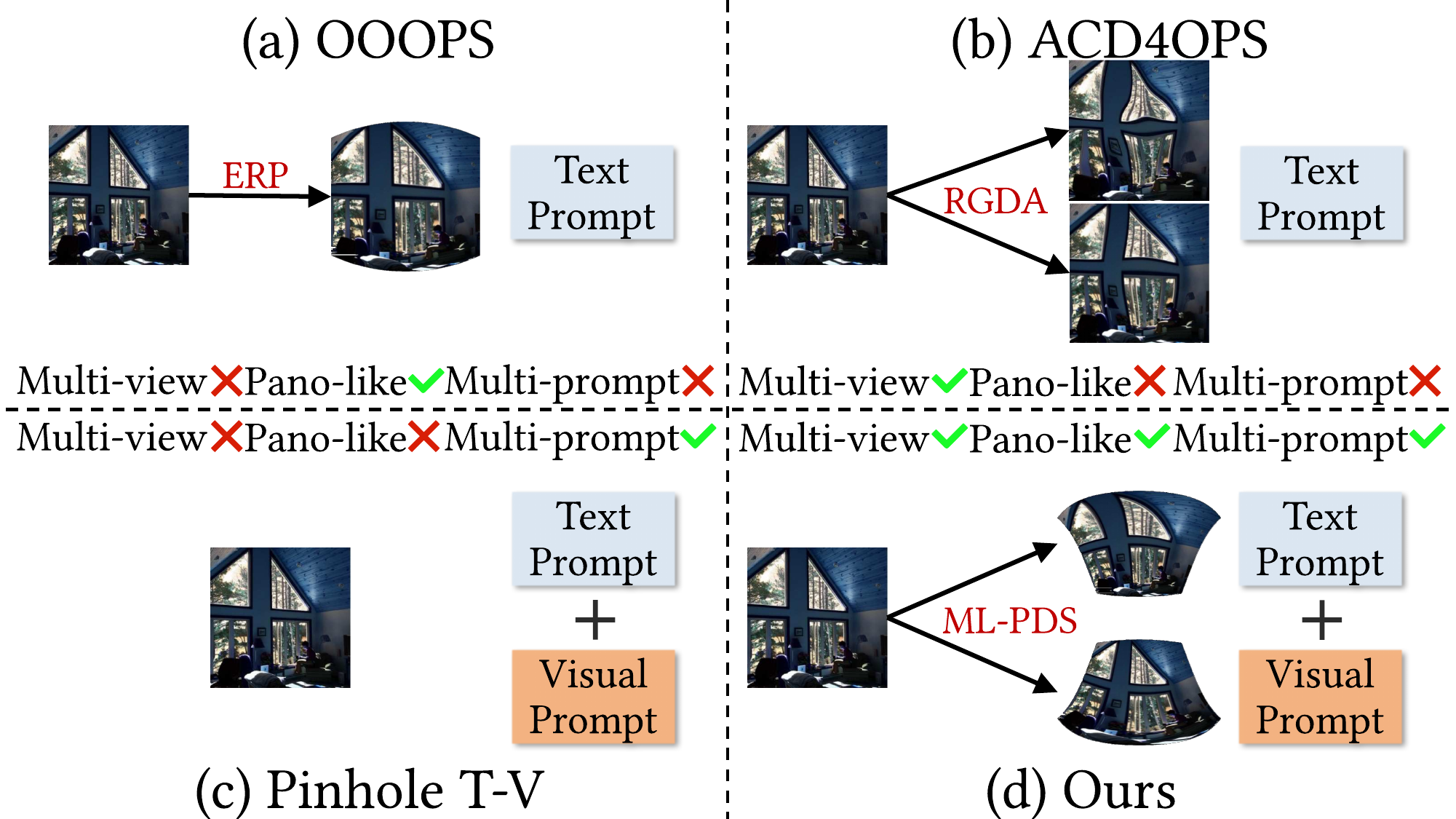}
\caption{Comparison of representative pinhole and OPS prompting paradigms. PanoTVP combines multi-view training, panorama-like source evidence, and text--visual prompt collaboration.}
\label{fig:core}
\end{figure}

Existing OPS methods mainly focus on geometric transfer: OOOPS~\cite{zheng2024open} combines Random Equirectangular Projection with a deformable adapter, whereas ACD4OPS~\cite{jiang2026augmenting} uses deformation augmentation and distortion-aware contrastive learning. These approaches improve robustness to panoramic distortion, but their classifiers still rely primarily on category-name text embeddings. Although text provides a transferable semantic anchor, it does not capture localized appearance, context, scale, or boundary cues in labeled source regions. Consequently, source-region evidence remains underused. The challenge is to adapt it to ERP geometry while keeping visual additions subordinate to class-name queries for unseen or fine-grained targets.

A natural solution is to use source-region visual prompts to complement text-based recognition. However, pinhole visual prompting cannot be transferred directly to source-only OPS: pinhole crops lack latitude-dependent ERP distortion, and source and target taxonomies may differ in naming and granularity, with some target classes having no direct source counterpart. Replacing target text prototypes with source visual prototypes could weaken open-vocabulary transfer and amplify source bias. The source-only protocol also prohibits using target panoramas to construct or adapt the prompt bank.

We introduce \textbf{PanoTVP}, a source-only framework for panorama-aware text--visual prompt collaboration. Its core \textbf{Text-Visual Prompt Collaboration (TVPC)} module augments mask classification with labeled source-region evidence. For each target class, its frozen text embedding retrieves semantically related source prompts, while the original text logit remains primary. This text-guided retrieval avoids requiring exact source-label matches. Rather than replacing the classifier with a visual prototype, TVPC treats retrieval as evidence selection: text semantics determine which source classes are relevant, and the visual residual is used only when its compatibility is sufficiently reliable. A compatibility-gated, bounded residual lets appearance cues complement rather than replace the text anchor, preserving queries for unseen or differently granular classes while attenuating mismatched visual support.

Two additional components provide panorama awareness. \textbf{Multi-Latitude Panoramic Distortion Synthesis (ML-PDS)} generates controlled source views across ERP latitude bands and applies the same panorama-like view family to segmentation training and prompt-bank construction. The resulting bank and segmenter therefore observe a shared distortion family, keeping retrieved visual evidence aligned with the geometry encountered by the decoder and the feature distribution used during training. \textbf{Distortion-Consistent Prompt Adaptation (DCPA)} enforces structural, prompt-level, and semantic consistency between original and distorted views. Together, TVPC adds localized visual evidence, ML-PDS matches its geometry, and DCPA regularizes paired views in a unified source-only pathway. To our knowledge, PanoTVP is the first framework to introduce source-only, panorama-aware text--visual prompt collaboration into OPS.

Our contributions are summarized as follows:
\begin{itemize}
    \item We present PanoTVP, a unified source-only framework that combines transferable text semantics with localized source-region visual evidence for open-vocabulary mask recognition in panoramic imagery.
    \item We propose TVPC for text-anchored visual collaboration, ML-PDS for latitude-dependent segmentation training and prompt synthesis, and DCPA for structural, prompt-level, and semantic consistency across original and distorted source views.
    \item Experiments on Stanford2D3D, DensePASS, and Matterport3D demonstrate consistent improvements, while ablations and targeted analyses validate the proposed components and their coordinated design.
\end{itemize}

\begin{figure*}[t]
\centering
\includegraphics[width=0.98\textwidth]{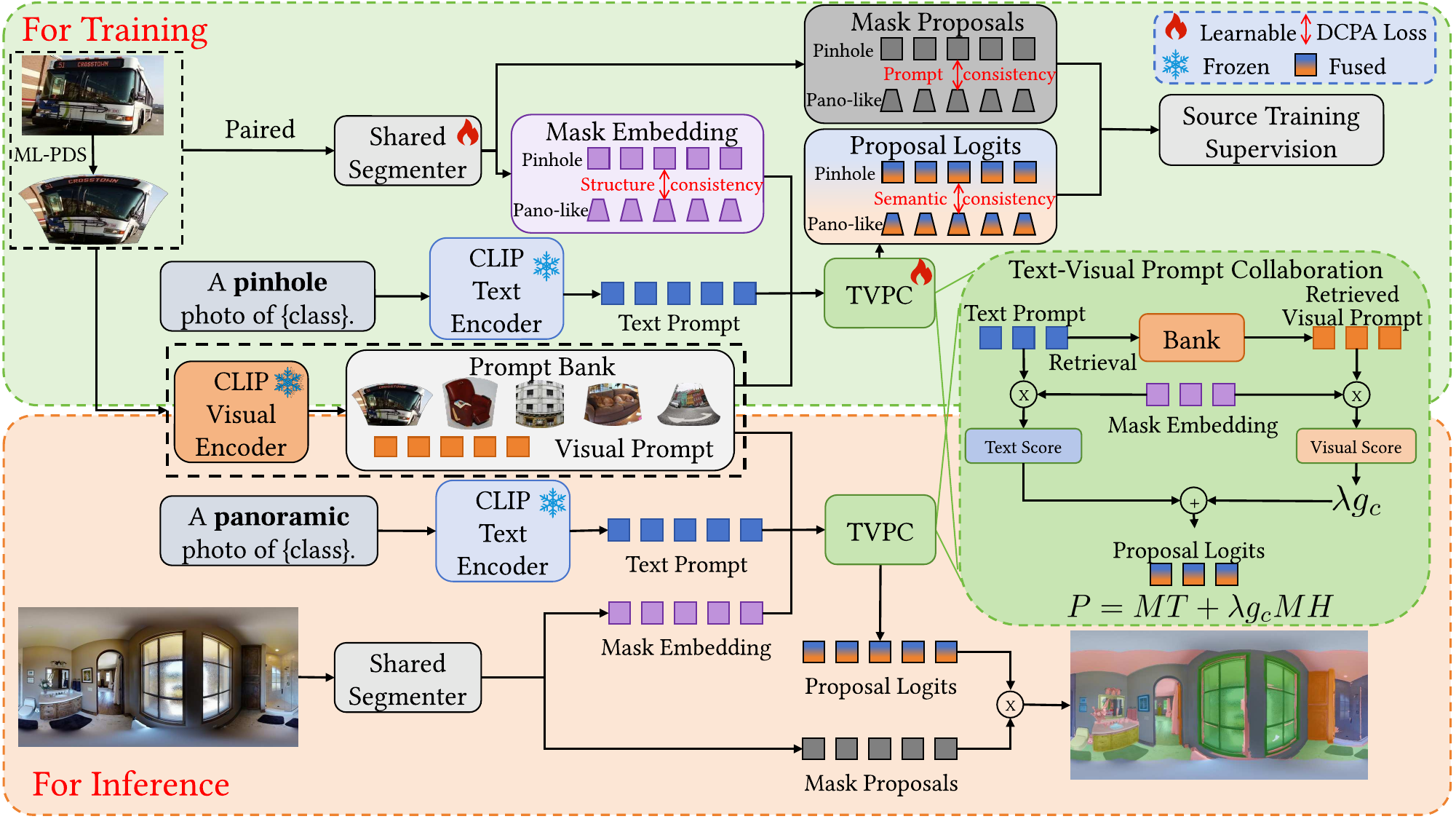}
\caption{Overview of PanoTVP. During source-only training, ML-PDS constructs panorama-like source pairs and prompt views, TVPC learns text-anchored visual collaboration, and DCPA regularizes paired predictions. At inference, target panoramas are segmented using target class names and the fixed source prompt bank, without target-domain training.}
\label{fig:framework}
\end{figure*}

\section{Related Work}

\paragraph{Panoramic segmentation.}
Panoramic segmentation addresses ERP mismatch through specialized representations and pinhole-to-panorama transfer. Spherical convolutions and distortion-aware filters adapt feature sampling to ERP geometry \cite{su2017learning,coors2018spherenet,tateno2018distortion}. Tangent Images~\cite{eder2020tangent} uses local tangent views, while HoHoNet and PanoFormer model horizontal structure and global context \cite{sun2021hohonet,shen2022panoformer}. Pinhole-to-panorama adaptation uses contextual transfer, style and distortion separation, or geometry-aware neighborhoods \cite{ma2021densepass,zhang2022transfer,zheng2023dppass,zheng2023datr,li2023sgat4pass}. PanoSAMic~\cite{chamseddine2027panosamic} fuses original and shifted panoramas under target supervision for fixed classes. Although effective for panoramic feature transfer, these approaches generally assume a fixed label space and do not address class-level evidence transfer for open-vocabulary recognition.

\paragraph{Open panoramic segmentation.}
OPS was formalized by \citet{zheng2024open}, with models trained on labeled, FoV-restricted pinhole images and evaluated on panoramas under an open target vocabulary. OOOPS~\cite{zheng2024open} combines Random Equirectangular Projection with a deformable adapter. ACD4OPS~\cite{jiang2026augmenting} further uses Gaussian deformation and distortion-aware contrastive learning. Both methods, however, retain category-name text embeddings as the principal class representations in the mask classifier. Adapting class-level recognition evidence and reusing localized source regions therefore remain unresolved. Open mIoU~\cite{zhou2025rethinking} complements conventional mIoU by crediting semantic compatibility beyond exact label agreement. Thus, existing OPS methods adapt panoramic features but do not explicitly transfer localized source-region evidence into class recognition. PanoTVP introduces that evidence into the recognition pathway while retaining text semantics.

\paragraph{Multimodal prompts.}
Dense vision--language alignment supports open-vocabulary recognition \cite{li2022language,ghiasi2022open,xu2022groupvit}, with mask-level extensions based on adapters, feature aggregation, and unified heads \cite{xu2023side,liang2023open,cho2023catseg,zhang2023openseed}. Prompt learning adapts textual context or visual tokens \cite{zhou2022cocoop,zhou2022coop,jia2022visual}. Local regions and reference images also provide visual evidence \cite{zhong2022regionclip,feng2022promptdet,luddecke2022image}. FOSSIL retrieves synthetic references and DPSeg pairs text with generated visual prompts \cite{barsellotti2024fossil,zhao2025dpseg}. RNS adapts per image with retrieved support \cite{aravanis2026rns}, and COSINE unifies open-vocabulary and in-context segmentation with text and image prompts \cite{liu2025cosine}. These methods show that visual evidence complements language-based recognition, but primarily target pinhole imagery. PanoTVP addresses ERP distortion and vocabulary mismatch by building its prompt bank from labeled source regions transformed to reflect ERP geometry, with frozen target-class text as the semantic anchor.

\section{Method}

\subsection{Problem Setup}

Let $\mathcal{D}_s=\{(x_s^i,y_s^i)\}_{i=1}^{N_s}$ be a labeled pinhole dataset with vocabulary $\mathcal{C}_s$. The target provides ERP panoramas $\mathcal{X}_t$ and vocabulary $\mathcal{C}_t$, which may contain unseen or differently granular classes. Under the source-only protocol, target images, annotations, pseudo-labels, and target-derived prompts are excluded from training and bank construction; the model learns only from $\mathcal{D}_s$ and segments $\mathcal{X}_t$ using $\mathcal{C}_t$.

PanoTVP uses a CLIP-based mask classifier: the decoder produces a normalized query embedding $u_q\in\mathbb{R}^d$, and the frozen text encoder produces $t_c\in\mathbb{R}^d$ for each $c\in\mathcal{C}_t$. The standard logit is $u_q^\top t_c$; PanoTVP preserves it and adds a learned residual from labeled source regions.

\subsection{Overview}

Figure~\ref{fig:framework} summarizes training and inference. ML-PDS supplies paired images and panorama-like bank views; TVPC retrieves and integrates their evidence; DCPA regularizes structure, query--prompt relations, and semantics across pairs. This coupling is intentional: the source-view family used to train mask features also determines the evidence stored in the bank, preventing segmentation and recognition from seeing inconsistent source geometry. Inference retains the segmenter, target text, fixed bank, and TVPC, with no target training or prompt mining.

\subsection{Multi-Latitude Panoramic Distortion Synthesis}

Pinhole visual prompts lack latitude-dependent ERP distortion. In ERP, vertical intervals are uniform in latitude but spherical area scales with $\cos\ell$, so appearance deformation varies with latitude. RERP~\cite{zheng2024open} exposes OPS models to an ERP pattern and RGDA~\cite{jiang2026augmenting} adds random Gaussian fields; ML-PDS instead uses explicit latitude bands so segmentation and TVPC bank views share a controlled panorama-like shape family. It is source-side augmentation, not target-camera estimation.

Given labeled pinhole image $x_s$ and mask $y_s$, ML-PDS generates a paired view
\begin{equation}
\label{eq:mlpds}
(\tilde{x}_s, \tilde{y}_s) = \mathcal{T}_{\phi}(x_s, y_s),
\end{equation}
where $\mathcal{T}_{\phi}$ is a latitude-conditioned perspective-to-ERP warp and $\phi=(\ell,f_h,b)$ contains camera latitude $\ell$, horizontal field of view $f_h$, and valid-region crop parameter $b$. We preserve aspect ratio and set the short edge to 640 pixels. We sample $f_h\in\{80^\circ,90^\circ,100^\circ\}$ and $\ell\in\{-30^\circ,-20^\circ,\ldots,30^\circ\}$, with yaw fixed to zero, and construct the inverse map on a $1280\times2560$ ERP work canvas. RGB values are sampled bilinearly, categorical masks use nearest-neighbor sampling, invalid image pixels are zeroed, and invalid labels receive ignore index 255. This interpolation split avoids creating nonexistent class ids while retaining smooth RGB warps.

Image and label share the same sampled $\phi$, preserving exact source-content correspondence across each pair. This is essential for DCPA: its structural and semantic terms should measure behavior under changed projection, not differences between independently warped instances. Applying the same view family to bank regions likewise keeps the deformation range of retrieved TVPC evidence aligned with the mask features it complements.

\begin{figure}[t]
\centering
\includegraphics[width=0.92\columnwidth]{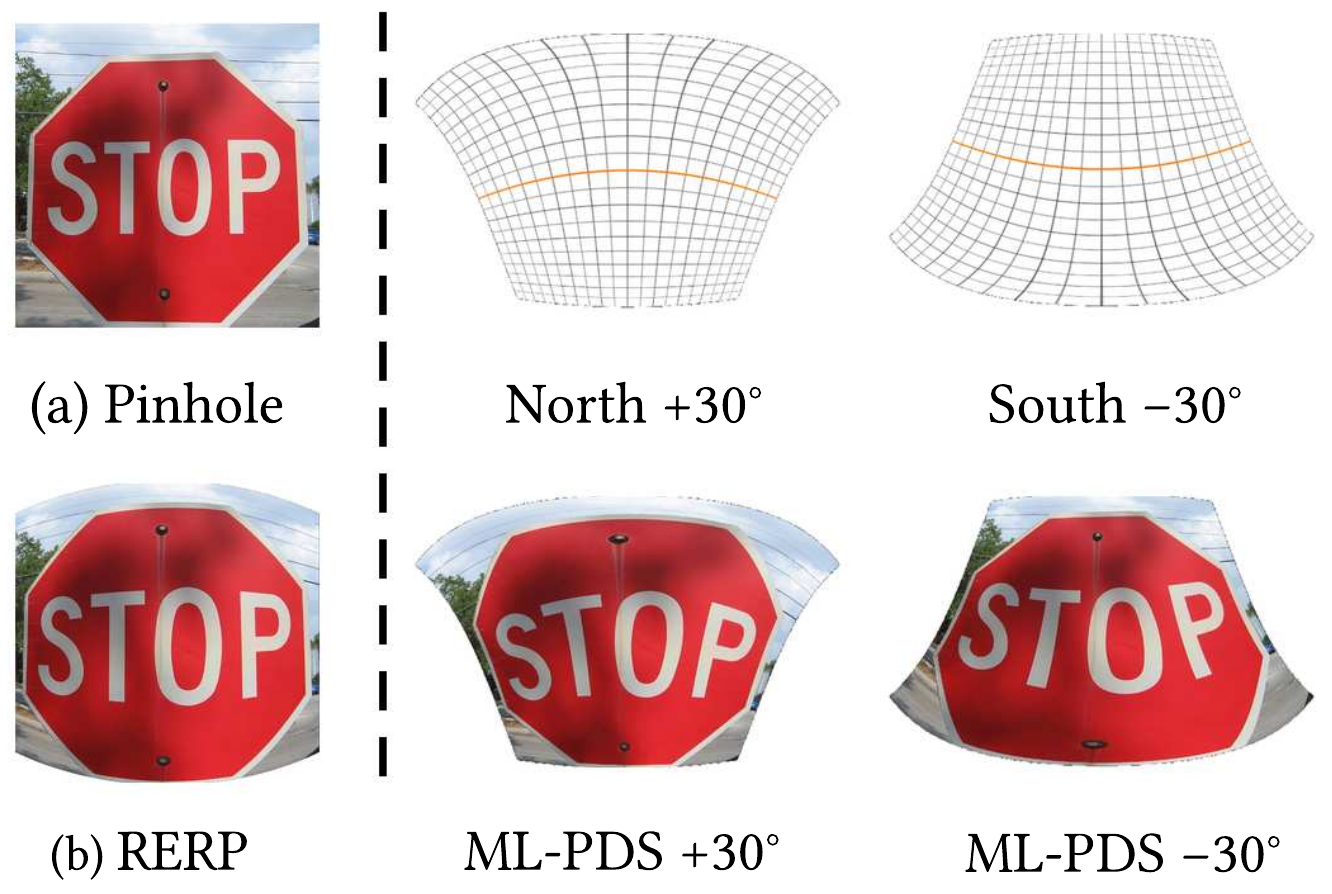}
\caption{ML-PDS exposes source evidence to sampled ERP latitudes up to $\pm30^\circ$.}
\label{fig:panodas}
\end{figure}

Projection leaves an irregular valid footprint. ML-PDS finds its bounding box, expands it by a random factor in $[1.05,1.15]$, square-pads, and resizes to $640\times640$. If valid pixels occupy less than 0.45, parameters are resampled up to 12 times and the best candidate is retained. Image and mask share the transform, keeping every generated pixel traceable to labeled source data.

We use a curriculum because strong distortion can disrupt early category learning. Let $\rho(t)$ be the fraction of pair slots containing a real ML-PDS view; inactive slots repeat the original image. We interpolate through $(0,0.25)$, $(10\mathrm{k},0.35)$, $(30\mathrm{k},0.70)$, $(50\mathrm{k},1.00)$, and $(60\mathrm{k},1.00)$, moving from mostly recognizable source content to full paired-view exposure.

ML-PDS has two coupled outputs: paired views train panorama-aware features, and their labeled regions populate the source bank. Without the second path, the segmenter would see ERP-like deformation while TVPC still retrieved pinhole evidence. ML-PDS is therefore prompt-view synthesis as well as image augmentation.

\subsection{Text-Visual Prompt Collaboration}

TVPC is the core recognition module. Text can name an arbitrary class but does not show its local appearance, context, scale, or boundaries; labeled regions provide these cues. Because source and target vocabularies differ, a source prototype can also introduce bias. TVPC therefore follows one principle: \emph{text decides the queried class; source visuals provide only a bounded description of its appearance}.

\textbf{Source prompt bank.} A frozen CLIP ViT-B/16 image encoder maps object-focused and contextual crops from each source mask to normalized slots, ranked by source-side text alignment and representativeness. The full model uses ML-PDS-transformed candidates, while the matched geometry control uses original-view candidates; each bank is paired with its trained checkpoint. The bank remains fixed across target images, so class adaptation comes from text-conditioned retrieval and the bounded residual rather than target-specific prototype mining. We retain at most eight slots for each of 171 source classes, giving a $171\times8\times512$ serialized bank of 3.48 MB including metadata. Target images never enter its construction. For each connected source mask region, we extract an object-focused crop and a wider context crop. We use tight, medium, and wide context scales and filter crops by source-mask purity. Medium and wide crops use purity thresholds relaxed by 0.05 and 0.10, respectively, with a minimum threshold of 0.50. We rank candidates within each class by a weighted sum of cosine similarity to the frozen class text and to the class visual centroid. The text term has weight 0.70 for thing classes and 0.45 for stuff classes. Slot selection retains both crop types when available.

Let $\mathcal{B}=\{(q_{a,j},m_{a,j},\eta_{a,j})\}$, where $q_{a,j}$ is slot $j$ of source class $a$, $m_{a,j}\in\{0,1\}$ denotes validity, and $\eta_{a,j}$ records crop type and scale. We first summarize each source class by
\begin{equation}
\label{eq:source_proto}
\bar q_a=\mathrm{Norm}\left(
\frac{\sum_jm_{a,j}q_{a,j}}{\sum_jm_{a,j}}
\right).
\end{equation}
For each target class name $c$, the frozen text embedding $t_c$ retrieves semantically related source classes:
\begin{equation}
\label{eq:retrieval}
\mathcal{A}_k(c)=\mathrm{TopK}_{a}\, s(t_c,\bar{q}_a),
\end{equation}
where $s$ is cosine similarity and $k=5$. Using the five nearest source centroids accommodates aliases and classes without exact source-name matches: a target ``sofa'' can retrieve ``couch'', and ``traffic sign'' can retrieve ``stop sign''. All valid slots and their metadata from these retrieved classes are passed to PromptEncoder.

\textbf{Visual evidence aggregation.} Let $\Omega_c$ contain the valid slots from the retrieved classes. We summarize the retrieved slots using their normalized mean:
\begin{equation}
\label{eq:visual_proto}
v_c=\mathrm{Norm}\left(\frac{1}{|\Omega_c|}
\sum_{(a,j)\in\Omega_c}q_{a,j}\right).
\end{equation}
A learnable PromptEncoder $F_\theta$ aggregates the text query and retrieved slots:
\begin{equation}
\label{eq:prompt_encoder}
h_c=\mathrm{Norm}\bigl(F_\theta(t_c,\{(q_{a,j},\eta_{a,j})\}_{\Omega_c})\bigr),
\end{equation}
\begin{table*}[t]
\centering
\small
\setlength{\tabcolsep}{2.5pt}
\begin{tabularx}{\textwidth}{@{}lc|YYY|Y|YYY|Y@{}}
\thickhline
& & \multicolumn{4}{|c|}{mIoU} & \multicolumn{4}{c}{Open mIoU} \\
\cline{3-6}\cline{7-10}
Method & \#P & S2D3D & DenseP. & M3D & Avg. & S2D3D & DenseP. & M3D & Avg. \\
\hline
OOOPS~\cite{zheng2024open} & 158.64 & 44.50 & 47.00 & 31.20 & 40.90 & 49.51 & 53.57 & 32.50 & 45.19 \\
ACD4OPS$^\dagger$~\cite{jiang2026augmenting} & - & 45.50 & 49.10 & 31.90 & 42.17 & - & - & - & - \\
\textbf{PanoTVP} & 161.79 & \textbf{46.72} & \textbf{50.25} & \textbf{32.92} & \textbf{43.30} & \textbf{50.88} & \textbf{55.94} & \textbf{39.13} & \textbf{48.65} \\
\thickhline
\end{tabularx}
\caption{Overall mIoU and Open mIoU (\%). Avg. is the mean over the three benchmarks. ACD4OPS$^\dagger$ values are reported from the original paper; no public implementation is available, so its Open mIoU is unavailable.}
\label{tab:main_results}
\end{table*}

PromptEncoder uses text-conditioned pooling across crop scales and local/context types. Within each crop group, masked softmax weights the valid slots by text--slot cosine similarity at temperature 0.07. Learned scale weights combine the three crop scales, followed by a sigmoid gate over local and context summaries. The encoder masks missing groups and projects the concatenated text and visual summaries through a $1024	o512	o512$ ReLU MLP. The mean $v_c$ determines whether the retrieved evidence is compatible, whereas $h_c$ learns how that evidence contributes to recognition.

\textbf{Bounded text--visual collaboration.} We treat the text--visual cosine as a source-only compatibility diagnostic rather than a calibrated reliability probability, and use it only to continuously bound the visual residual:
\begin{equation}
\label{eq:gate}
r_c=s(t_c,v_c), \quad
g_c=\sigma\left(\frac{r_c-0.30}{0.05}\right),
\end{equation}
with $g_c=0$ when $\Omega_c$ is empty. The threshold 0.30 is the midpoint, and temperature 0.05 controls how gradually visual evidence is admitted. Crucially, collaboration occurs at the classifier logit rather than by replacing the text prototype. For mask query $u_q$,
\begin{equation}
\label{eq:fusion}
z_{q,c}=u_q^\top t_c+\lambda g_c\,u_q^\top h_c,
\qquad \lambda=0.35.
\end{equation}
The first term is the original open-vocabulary text logit and is never switched off. Because $u_q$, $t_c$, and $h_c$ are unit-normalized and $g_c\in[0,1]$, the magnitude of the visual contribution is at most $\lambda$. If $\Omega_c$ is empty, $g_c=0$ and the classifier reduces exactly to text-only recognition. Otherwise, compatibility smoothly attenuates the residual without altering the text path.

\subsection{Distortion-Consistent Prompt Adaptation}

DCPA regularizes the interaction between ML-PDS paired views and TVPC prompts. Standard segmentation supervision alone does not ensure consistency in predicted structures, query--prompt relations, or semantic outputs. This dependency is deliberate: ML-PDS supplies the original/distorted pairs, while TVPC supplies the prompt relations and collaborative logits on which DCPA operates.

We organize DCPA into three complementary losses. For each valid original/distorted pair $(o,d)\in\mathcal{M}$, a compact mask signature $\psi$ summarizes occupancy, variation, gradients, and projection profiles. \textbf{Structural consistency} preserves this shape summary and adds boundary/thin-region supervision:
\begin{equation}
\mathcal{L}_{\mathrm{structure}}=
\frac{w_{\mathrm{sig}}}{|\mathcal{M}|}\sum_{(o,d)\in\mathcal{M}}
\mathrm{SmoothL1}(\psi_o,\psi_d)+w_{\mathrm{bt}}\mathcal{L}_{\mathrm{bt}}.
\end{equation}
The structural consistency loss serves as an auxiliary training regularizer alongside the primary segmentation loss.
For class-matched positive queries $\mathcal{P}$, \textbf{prompt consistency} aligns the paired query means $\mu_{o,c},\mu_{d,c}$ and anchors the collaborative prompt $h_c$ to frozen text $t_c$ and retrieved visual evidence $v_c$:
\begin{equation}
\begin{split}
\mathcal{L}_{\mathrm{prompt}}={}&\frac{w_{\mathrm{pair}}}{|\mathcal{P}|}
\sum_{(o,d,c)\in\mathcal{P}}[1-s(\mu_{o,c},\mu_{d,c})]\\
&+\frac{w_{\mathrm{align}}}{2|\mathcal{V}|}
\sum_{c\in\mathcal{V}}[2-s(h_c,t_c)-s(h_c,v_c)].
\end{split}
\end{equation}
Finally, \textbf{semantic consistency} compares view-level class distributions independently of query order:
\begin{equation}
\mathcal{L}_{\mathrm{semantic}}=
\frac{1}{2|\mathcal{M}|}\sum_{(o,d)\in\mathcal{M}}
\left[D_{\mathrm{KL}}(\pi_o\|\pi_d)+D_{\mathrm{KL}}(\pi_d\|\pi_o)\right].
\end{equation}
Together, these losses encourage stable recognition under controlled geometric deformation.

The complete source-training objective groups these terms at the conceptual level:
\begin{equation}
\label{eq:objective}
\mathcal{L}=\mathcal{L}_{\mathrm{seg}}+
\alpha_s\mathcal{L}_{\mathrm{structure}}+
\alpha_p\mathcal{L}_{\mathrm{prompt}}+
\alpha_m\mathcal{L}_{\mathrm{semantic}}.
\end{equation}
At inference, ML-PDS transformations and DCPA losses are not executed; only the learned segmenter, fixed source bank, and TVPC classifier are retained.

\section{Experiments}

\begin{table*}[t]
\centering
\small
\setlength{\tabcolsep}{1mm}
\begin{tabular*}{\textwidth}{@{\extracolsep{\fill}}l*{8}{c}|*{3}{c}|cc@{}}
\toprule
& \multicolumn{8}{c|}{Seen} & \multicolumn{3}{c|}{Unseen} & \multicolumn{2}{c}{Overall} \\
\cmidrule(lr){2-9}\cmidrule(lr){10-12}\cmidrule(lr){13-14}
Method & \rotatebox{90}{Ceiling} & \rotatebox{90}{Chair} & \rotatebox{90}{Door} & \rotatebox{90}{Floor} & \rotatebox{90}{Sofa} & \rotatebox{90}{Table} & \rotatebox{90}{Wall} & \rotatebox{90}{Window} & \rotatebox{90}{Bookcase} & \rotatebox{90}{Board} & \rotatebox{90}{Clutter} & mIoU & Open mIoU \\
\midrule
\multicolumn{14}{c}{Close-Vocabulary} \\
\midrule
Trans4PASS~\cite{zhang2022trans4pass} & 81.8 & 59.7 & 54.6 & 88.8 & 34.6 & 53.9 & 68.1 & 51.0 & 51.1 & 60.6 & 37.9 & 52.1 & -- \\
360BEV~\cite{teng2024bev} & 82.7 & 62.7 & 58.8 & 90.8 & 45.2 & 57.1 & 71.1 & 57.6 & 55.5 & 63.6 & 39.9 & 54.4 & -- \\
\midrule
\multicolumn{14}{c}{Open-Vocabulary} \\
\midrule
SAN~\cite{xu2023side} & 66.5 & 52.1 & 45.0 & 49.3 & 31.8 & 49.2 & 50.0 & 53.4 & 39.6 & 51.5 & 10.7 & 38.50 & 39.50 \\
CAT-Seg~\cite{cho2023catseg} & 66.8 & 51.4 & 47.4 & 50.7 & 31.2 & \nd{47.5} & 51.4 & 53.5 & 42.3 & 51.6 & 8.0 & 38.60 & 39.60 \\
OpenSeeD~\cite{zhang2023openseed} & 67.0 & 51.6 & 47.5 & 50.0 & 31.4 & 47.1 & 51.7 & 53.6 & 42.0 & 51.8 & 8.4 & 38.70 & 40.00 \\
OOOPS~\cite{zheng2024open} & 73.9 & 54.3 & \nd{52.7} & 87.0 & \nd{37.0} & \nd{47.5} & 61.4 & 55.7 & 46.4 & 52.1 & \nd{10.9} & 44.50 & \nd{49.51} \\
ACD4OPS~\cite{jiang2026augmenting} & \nd{79.3} & \nd{54.5} & \fs{55.1} & \nd{88.7} & 35.2 & \fs{47.7} & \fs{64.8} & \fs{57.4} & \fs{48.9} & \nd{52.6} & 6.7 & \nd{45.50} & -- \\
\textbf{PanoTVP} & \fs{80.5} & \fs{56.6} & 51.9 & \fs{89.0} & \fs{37.7} & 45.4 & \nd{64.6} & \nd{57.1} & \nd{47.1} & \fs{61.6} & \fs{16.0} & \fs{46.72} & \fs{50.88} \\
\bottomrule
\end{tabular*}
\caption{Stanford2D3D per-class IoU and Open mIoU (\%), grouped by source-taxonomy coverage and ordered within groups by decreasing WordNet relatedness. The best open-vocabulary result is bold, and the second-best is underlined.}
\label{tab:s2d3d_perclass}
\end{table*}

\begin{table*}[t]
\begin{minipage}[t]{0.48\textwidth}
\centering
\small
\setlength{\tabcolsep}{1.5pt}
\begin{tabularx}{\linewidth}{@{}ccc|YYY|Y@{}}
\thickhline
TVPC & ML-PDS & DCPA & S2D3D & DenseP. & M3D & Avg. \\
\hline
 & & & 44.50 & 47.00 & 31.20 & 40.90 \\
\checkmark & & & 45.95 & 47.25 & 31.58 & 41.59 \\
\checkmark & \checkmark & & 45.72 & 49.43 & 31.49 & 42.21 \\
\checkmark & \checkmark & \checkmark & \textbf{46.72} & \textbf{50.25} & \textbf{32.92} & \textbf{43.30} \\
\thickhline
\end{tabularx}
\captionof{table}{Cumulative ablation (mIoU, \%). DCPA is defined only on TVPC+ML-PDS and therefore appears only in the complete configuration.}
\label{tab:ablation}
\end{minipage}
\hfill
\begin{minipage}[t]{0.48\textwidth}
\centering
\small
\setlength{\tabcolsep}{2pt}
\begin{tabularx}{\linewidth}{@{}C{1.10}|C{0.75}|C{1.55}|C{1.00}C{0.90}|C{0.70}@{}}
\thickhline
Relation & \# & Example $t\!\rightarrow\!s$ & OOOPS & Ours & $\Delta$ \\
\hline
Exact & 19 & chair $\rightarrow$ chair & 52.15 & 53.76 & \textbf{+1.61} \\
Alias & 4 & sofa $\rightarrow$ couch & 32.65 & 34.21 & \textbf{+1.56} \\
Rel. & 26 & floor $\rightarrow$ carpet & 35.85 & 38.79 & \textbf{+2.95} \\
Open & 3 & bathtub $\rightarrow$ sink & 14.70 & 16.95 & \textbf{+2.25} \\
\thickhline
\end{tabularx}
\captionof{table}{Class IoU of full PanoTVP and OOOPS~\cite{zheng2024open}, macro-averaged by retrieval relation. Open denotes no mapped counterpart. $\Delta$ uses unrounded means.}
\label{tab:retrieval_groups}
\end{minipage}
\end{table*}

\subsection{Datasets and Evaluation Metrics}

We follow the OPS source-only protocol, training on COCOStuff-164k~\cite{caesar2018cocostuff} and evaluating on Stanford2D3D~\cite{armeni2017joint}, DensePASS~\cite{ma2021densepass}, and Matterport3D~\cite{chang2017matterport3d}. These standard OPS benchmarks cover complementary indoor and outdoor panoramic settings. Stanford2D3D contains 1,413 indoor panoramas and 13 classes; its reported mIoU is the arithmetic mean of three independently evaluated folds. Table~\ref{tab:s2d3d_perclass} omits \emph{beam} and \emph{column} for compactness because both are consistently absorbed into adjacent wall and ceiling regions; they remain included in mIoU. DensePASS contains 100 outdoor test panoramas and 19 street-scene classes. Matterport3D uses the standard 772-image indoor subset and 20 classes.

We report both conventional mIoU and Open mIoU. Conventional mIoU requires exact agreement with the target label, whereas Open mIoU uses a WordNet-based soft-confusion matrix to credit semantically compatible predictions \cite{zhou2025rethinking}. For Stanford2D3D, both metrics are independently computed on the three predefined folds and then averaged.

\subsection{Implementation}

We train PanoTVP on public OOOPS~\cite{zheng2024open} with a ViT-B/16 backbone for 60k iterations at $640\times640$ on four RTX 3090 GPUs, with eight samples per GPU. AdamW uses a $10^{-4}$ learning rate and weight decay, 0.01 gradient clipping, and polynomial decay. Processed CLIP weights remain fixed except for the image positional embedding, optimized at $10^{-4}$; the segmentation-specific background text embedding is also learned. The ML-PDS ratio is 0.25/0.35/0.70/1.00/1.00 at 0/10k/30k/50k/60k iterations. TVPC uses $k=5$, $\lambda=0.35$, midpoint 0.30, and temperature 0.05. We select checkpoints by COCO source-validation mIoU. PanoTVP adds 3.15M parameters to OOOPS. We use published ACD4OPS~\cite{jiang2026augmenting} results and run all controlled analyses on OOOPS. ML-PDS and DCPA are training-only; target-vocabulary representations are cached for inference.

\subsection{Main Results}

\begin{figure*}[t]
\centering
\includegraphics[width=0.92\textwidth]{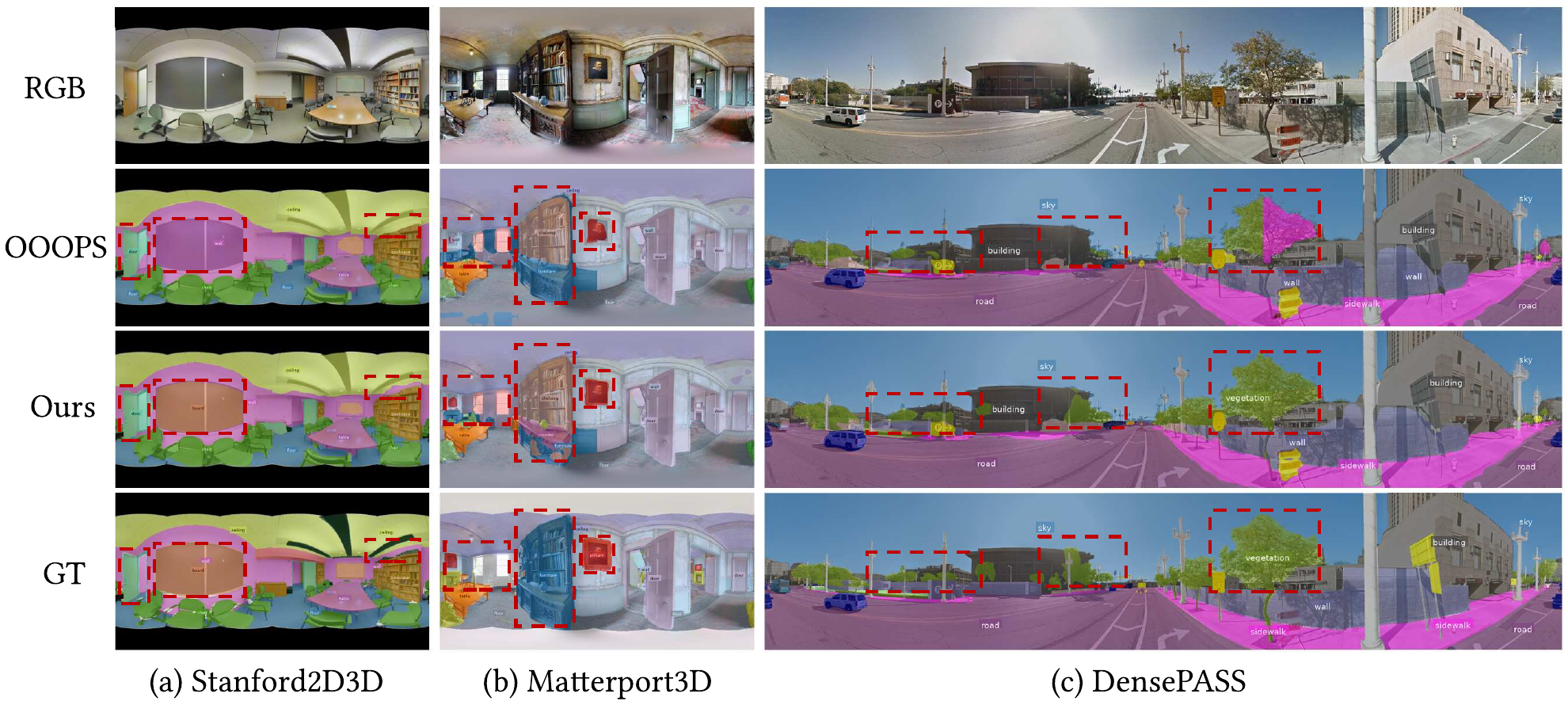}
\caption{Qualitative comparisons on three OPS benchmarks. Rows show RGB, OOOPS~\cite{zheng2024open}, PanoTVP, and ground truth; red boxes mark differences. On Matterport3D, PanoTVP resolves \emph{shelving} and \emph{counter} within coarsely annotated \emph{furniture}. ACD4OPS~\cite{jiang2026augmenting} is omitted because no implementation is available.}
\label{fig:qualitative}
\end{figure*}

Table~\ref{tab:main_results} reports PanoTVP mIoUs of 46.72, 50.25, and 32.92 on Stanford2D3D, DensePASS, and Matterport3D, respectively, surpassing the reported ACD4OPS~\cite{jiang2026augmenting} results by 1.22, 1.15, and 1.02 points. Its Open mIoU reaches 50.88, 55.94, and 39.13 on the three benchmarks. Table~\ref{tab:s2d3d_perclass} reports the Stanford2D3D per-class results. Improvements concentrate on categories for which retrieved source evidence provides useful appearance or contextual cues, while taxonomy-sensitive categories remain challenging. Figure~\ref{fig:qualitative} shows the corresponding spatial behavior. In the Matterport3D examples, PanoTVP can resolve \emph{shelving} and \emph{counter} regions within areas represented more coarsely as \emph{furniture} in the annotation, illustrating the finer vocabulary enabled by text-anchored recognition.

\begin{table*}[t]
\centering
\setlength{\tabcolsep}{2.5pt}
\begin{tabularx}{\textwidth}{@{}c c c|YYYYYY@{}}
\thickhline
Dataset & Training view & Bank views & Standard & Equat. & Mid & Polar & Seam & Sph. \\
\hline
S2D3D & Single-lat. ERP & Single-lat. ERP & 44.64 & 41.51 & 45.50 & 35.30 & 41.89 & 44.37 \\
 & ML-PDS & Single-lat. ERP & 46.08 & 43.02 & \textbf{46.79} & 35.65 & 43.35 & \textbf{45.85} \\
 & ML-PDS & ML-PDS & \textbf{46.67} & 42.60 & 46.72 & \textbf{36.13} & \textbf{43.49} & 45.48 \\
\hline
DensePASS & Single-lat. ERP & Single-lat. ERP & 48.70 & \textbf{44.26} & 49.77 & 50.32 & 47.22 & 47.82 \\
 & ML-PDS & Single-lat. ERP & 49.47 & 43.97 & 51.72 & \textbf{51.71} & 48.18 & 48.33 \\
 & ML-PDS & ML-PDS & \textbf{50.25} & 44.11 & \textbf{52.09} & 51.49 & \textbf{48.37} & \textbf{48.52} \\
\hline
M3D & Single-lat. ERP & Single-lat. ERP & 31.12 & 27.25 & 32.36 & 22.88 & 28.50 & 30.84 \\
 & ML-PDS & Single-lat. ERP & 31.74 & \textbf{28.02} & 32.66 & \textbf{24.72} & 28.15 & 31.47 \\
 & ML-PDS & ML-PDS & \textbf{32.92} & 28.01 & \textbf{33.31} & 24.05 & \textbf{29.15} & \textbf{31.60} \\
\thickhline
\end{tabularx}
\caption{ML-PDS view coupling and panoramic robustness (mIoU, \%); all rows use TVPC and full DCPA. Standard is full-image IoU; Equat./Mid/Polar cover $|\ell|\leq30^\circ$, $30^\circ<|\ell|\leq60^\circ$, and $|\ell|>60^\circ$; Seam uses the outermost 5\% width and Sph. cosine-latitude weighting.}
\label{tab:mlpds_joint}
\end{table*}

\subsection{Ablation Studies}

Table~\ref{tab:ablation} follows the components' dependency order. TVPC improves all three datasets and raises average mIoU from 40.90 to 41.59. ML-PDS increases it to 42.21, led by a 2.18-point DensePASS gain despite slight indoor decreases. DCPA then yields the complete model and the best average, 43.30. Because DCPA operates on ML-PDS pairs and TVPC prompts, the final row is the dependent full configuration, not an independent DCPA-only estimate.

\subsection{Class-Wise Transfer Patterns}

Table~\ref{tab:s2d3d_perclass} shows non-uniform transfer. Relative to OOOPS, PanoTVP improves \emph{board}, \emph{ceiling}, \emph{clutter}, and \emph{wall} by 9.5, 6.6, 5.1, and 3.2 points, while \emph{table} and \emph{door} decrease by 2.1 and 0.8 points. These outcomes separate effective transfer from evidence mismatch.

Positive transfer occurs when retrieval provides compatible context or coherent surface cues. \emph{Board} and \emph{clutter} benefit from indoor context, consistent with Section~4.6, while \emph{ceiling} and \emph{wall} benefit from panorama-aware modeling of large ERP surfaces. This supports bounded visual evidence as a complement to text.

Negative changes are consistent with appearance or prompt-granularity mismatch. Stanford2D3D \emph{table} often denotes office or classroom desks, whereas retrieved COCO regions mainly show household or dining tables, reducing IoU from 47.5 to 45.4. Better-matched Matterport3D tables improve from 23.9 to 27.6. For \emph{door}, slots emphasize panels, textures, or handles, providing spatially incomplete evidence and reducing IoU from 52.7 to 51.9.

These observations clarify that effective transfer depends on appearance coverage and complete-instance evidence, motivating broader source coverage and context-aware slot selection while preserving target-independent bank construction.

\subsection{System Gains by Class Relation}

Table~\ref{tab:retrieval_groups} groups 52 target entries by source relation. Full PanoTVP improves over OOOPS by 1.61, 1.56, 2.95, and 2.25 points for Exact, Alias, Related, and Open, respectively. Gains beyond Exact show that the full system can improve recognition for classes without an identical source label. Exact classes may still be affected by appearance shift. The unchanged text logit and bounded $g_c$ modulate evidence without replacing the query.

\subsection{ML-PDS Pathway and Panoramic Robustness}

Table~\ref{tab:mlpds_joint} holds TVPC and full DCPA fixed. ML-PDS training with a single-latitude bank gains 1.44/0.77/0.62 mIoU on S2D3D/DensePASS/M3D; extending ML-PDS to the bank adds 0.59/0.78/1.18. On DensePASS, equatorial IoU is nearly unchanged, while mid-latitude, polar, seam, and sphere-weighted IoU improve by 2.32/1.17/1.15/0.70 points, localizing gains beyond the equator.

\section{Conclusion}

PanoTVP introduces source-only text--visual prompt collaboration for OPS while preserving text as the semantic anchor. TVPC retrieves localized source evidence through a bounded residual; ML-PDS aligns segmentation training and bank construction with ERP geometry; and DCPA regularizes behavior across paired source views. Gains on three benchmarks show that geometric adaptation and class-level visual evidence are complementary. Broader prompt banks can better cover diverse appearances, while complete-instance evidence and context- and geometry-aware reasoning may improve boundaries and part--whole distinctions. Together, these results establish a practical path from pinhole supervision to open panoramic recognition.

\clearpage
\section*{Acknowledgments}

This research was supported in part by National Natural Science Foundation of China under Grant No. 62501221; in part by Zhejiang Provincial Natural Science Foundation of China under Grant No. LQN26F030023 and LR25F050003. The authors acknowledge the Supercomputing Center of Hangzhou Dianzi University for providing computing resources.

\bibliography{references}

\end{document}